%% file: main.tex
\documentclass[11pt,letterpaper]{article}

\usepackage[T1]{fontenc}
\usepackage[utf8]{inputenc}
\usepackage{lmodern}
\usepackage[margin=1in]{geometry}
\usepackage{amsmath,amssymb,mathtools,amsthm}
\usepackage{booktabs,array,graphicx}
\usepackage{enumitem}
\usepackage{microtype}
\microtypesetup{expansion=false}
\usepackage{xcolor}
\usepackage{tikz}
\usetikzlibrary{arrows.meta}
\usepackage[numbers,sort&compress]{natbib}
\usepackage{xurl}
\usepackage[hidelinks]{hyperref}
\usepackage{authblk}
\usepackage{orcidlink}

\hypersetup{
  pdftitle={Language-Mass Precision: A Measure-Theoretic View of Finite Logs and Infinite Model Languages},
  pdfauthor={Paolo Ceravolo, Samira Maghool, Sylvio Barbon Jr},
  pdfsubject={Process mining and model-language precision},
  pdfkeywords={process mining, precision, conformance checking, model language, language-mass precision, trace prior, overgeneralization}
}
\theoremstyle{plain}
\newtheorem{theorem}{Theorem}[section]
\theoremstyle{definition}
\newtheorem{definition}[theorem]{Definition}

\newcommand{\Lang}{\mathcal{L}}
\newcommand{\logsup}{\overline{L}}
\newcommand{\traceset}{\widetilde{L}}
\newcommand{\lang}{\mathcal{L}}
\newcommand{\lmp}{\mathrm{LMP}}
\newcommand{\sigstar}{\Sigma^{*}}

\definecolor{acc}{RGB}{26,84,100}
\definecolor{accl}{RGB}{213,228,232}
\definecolor{rule}{gray}{0.72}
\tikzset{
  place/.style={circle,draw,line width=.55pt,minimum size=4.4mm,inner sep=0pt},
  tran/.style={rectangle,draw,line width=.55pt,minimum width=5.4mm,
    minimum height=4.2mm,inner sep=1pt,font=\small},
  sil/.style={tran,fill=black,minimum width=3.0mm},
  arc/.style={-{Stealth[length=1.5mm,width=1.2mm]},line width=.55pt},
  tok/.style={circle,fill=black,minimum size=1.5mm,inner sep=0pt}
}

\title{Language-Mass Precision: A Measure-Theoretic View of Finite Logs and Infinite Model Languages}
\author[1]{Paolo Ceravolo\,\orcidlink{0000-0002-4519-0173}\thanks{Email: \href{mailto:paolo.ceravolo@unimi.it}{\texttt{paolo.ceravolo@unimi.it}}.}}
\author[2]{Samira Maghool\,\orcidlink{0000-0001-8310-2050}}
\author[3]{Sylvio Barbon Jr\,\orcidlink{0000-0002-4988-0702}}
\affil[1]{Department of Computer Science, University of Milan, Italy}
\affil[2]{Department of Information Science and Technology, Pegaso University, Italy}
\affil[3]{Department of Engineering and Architecture, University of Trieste, Italy}

\date{}

\begin{document}
\maketitle

\begin{abstract}
In process mining, precision assesses how much behaviour permitted by a process model is unsupported by the observed event log.  We propose Language-Mass Precision (LMP): a quotient-based measure of model-language precision, defined as the mass of observed traces admitted by the model divided by the mass of the entire model language. These masses are not empirical frequencies and do not constitute a stochastic model of the process. Rather, they are derived from a a fixed, full-support, reference measure that renders language precision well-defined for infinite languages and supports additive trace-level attribution of imprecision. We demonstrate that LMP satisfies the precision axioms of Tax et al. LMP separates precision from fitness, respects language inclusion, penalises overgeneralisation, and remains invariant under model-language equivalence. Under a geometric prior, LMP enables efficient exact computation for regular model languages. Evaluation on three heterogeneous real event logs shows that model rankings are largely stable under trace-prior variations and robust to log subsampling. 
\end{abstract}


\section{Introduction}

Process mining pipelines use process models to compare discovery results, check conformance, analyze variants, and support simulation or decision-making ~\cite{vanDerAalst2016,Carmona2018,ceravolo2024tuning}. In these pipelines, precision is distinct from fitness: fitness asks whether the model can reproduce the observed traces, while precision asks whether the model allows too much behavior not supported by the event log ~\cite{Buijs2012}. A model with high fitness but low precision may accept unrealistic executions, hide compliance deviations or make two processes appear similar when in fact one admits a much larger behavioural space than the other. 

Unfortunately, it is difficult to measure precision consistently. Process models may contain loops, meaning they can describe infinite languages, while event logs are finite samples. Silent transitions, duplicate labels, concurrency, and modelling choices can alter replay behaviour without changing the model language. Many implemented precision metrics use operational proxies, such as enabled transitions during replay, escaping edges in prefix automata, artificial negative events, projected automata or anti-alignments~\cite{MunozGama2010,Adriansyah2013AlignmentPrecision,Leemans2018Projected}. Tax et al. showed that established precision metrics may fail basic language-level axioms~\cite{Tax2018}; Syring, Tax, and van der Aalst later broadened this style of analysis to conformance propositions for recall, precision, and generalization~\cite{Syring2019ConformancePropositions}. Empirical work on process-discovery quality metrics also shows that the feasibility, optimism and sensitivity of measures differ~\cite{Janssenswillen2017QualityMeasures,tavares2022automating}.

Subsequent work has significantly clarified the landscape. Monotone precision and recall measures define behavioral quotients over languages~\cite{Polyvyanyy2020Monotone}. Entropy-based and partial-matching approaches broaden the scope of the comparison beyond exact trace equality~\cite{Kalenkova2019}. Stochastic conformance checking compares probability distributions over traces, for instance, using earth mover's distance or entropy-based precision and recall~\cite{Leemans2019EMSC,Leemans2023StochasticAware,Polyvyanyy2020Entropic}. These approaches are important. However, they also highlight that several different concepts are often grouped together: language precision, replay-based structural precision, partial behavioural similarity and stochastic conformance.

This paper isolates one of these quantities. We propose \emph{Language-Mass Precision} (LMP), a measure of model-language precision. Let $\mu$ be a fixed full-support probability measure over the trace space $\sigstar$. LMP is the fraction of model-language mass supported by the log:
\begin{equation}
  \lmp_{\mu}(L,M)=\frac{\mu(\traceset \cap \lang(M))}{\mu(\lang(M))}.
\end{equation}
Here $\traceset$ is the set of distinct traces observed in the event log, the variants, and $\lang(M)$ is the model language. The numerator represents the mass of observed variants that the model admits, while the denominator represents the total mass of all variants that the model admits. Therefore, LMP does not introduce a new quotient principle. It instantiates it with a new language measure: a normalized, full-support, trace-level additive mass over $\Sigma^*$. The measure $\mu$ is not estimated from trace frequencies and does not represent stochastic process behavior. Rather, it is an external reference measure that makes the quotient meaningful when $\lang(M)$ is large or infinite.

\noindent
The paper makes five contributions:
\begin{enumerate}[leftmargin=*]
    \item It defines LMP as a probability-mass quotient over the model language, giving additive trace-level attribution of imprecision.
    \item It demonstrate that LMP satisfies the precision axioms of Tax et al. for fixed full-support trace priors.
    \item It instantiates LMP with geometric and power-law priors and discusses exact versus bounded computation.
    \item It evaluates LMP on controlled benchmarks against PM4Py precision metrics and stochastic similarities, showing where the measures agree and where they intend to diverge.
    \item It evaluates LMP on three real event logs, characterising agreement and divergence with PM4Py precision and fitness measures, prior sensitivity, and stability under finite observed support.
\end{enumerate}

\section{Background and Problem Setting}

\subsection{Event Logs and Model Languages}

Let $\Sigma$ be a finite alphabet of activities.
A \emph{trace} is a finite sequence $\sigma=\langle a_1,\dots,a_n\rangle$
with $a_i\in\Sigma$; its \emph{length} is $|\sigma|=n$.  We write $\Sigma^{n}$ for the finite set of
traces of length exactly $n$, and
$
  \Sigma^{\leq K}=\bigcup_{n=0}^{K}\Sigma^{n}
$
, whereas $\Sigma^{*}$ is countably
infinite; this asymmetry is the source of the difficulty addressed in this
paper.  A \emph{language} is any subset of $\Sigma^{*}$.
An event log $L$ is a finite multiset of traces, i.e.\ a function
$L : \Sigma^* \to \mathbb{N}$ with finite support, where $L(\sigma)$ is the
number of cases whose trace is $\sigma$. The traces occurring in $L$ are its
\emph{variants}, and we write
$\widetilde{L} = \{\sigma \in \Sigma^* \mid L(\sigma) > 0\}$ for the support
of the log.
Every measure defined below reads the log only through $\traceset$, never through
the multiplicities.
A process model $M$ comes with an execution semantics, and that semantics
induces a model language $  \Lang(M)\subseteq\Sigma^{*}
$.
In this paper, $\Lang(M)$ denotes the set of complete visible traces that the
model can generate according to its semantics.  For an accepting Petri net, for
instance, this corresponds to visible traces executable from the initial
marking to a final marking. Silent transitions contribute no label and
identically labelled transitions are not distinguished, so many syntactically
different models induce the same language. 
Axiom~A4 in Section \ref{sec:axioms_req} asks that precision be a function of the language rather than of
the representative chosen for it.
So precision
should not be based on prefixes, enabled transitions, or replay states.
A log is fitting on a model when
\begin{equation}
  \traceset\subseteq\Lang(M).
\end{equation}
Precision is intended to quantify how much additional behavior in $\Lang(M)$ is
unsupported by $\traceset$.

\subsection{Axiomatic Requirements for Language Precision}\label{sec:axioms_req}

The informal notion of precision was made explicit by Tax et al. through the proposal of axioms~\cite{Tax2018}. 
We use these axioms as a specification of \emph{language precision}, while Syring et al.'s broader conformance propositions delimit related dimensions such as \textit{fitness} and \textit{generalization} \cite{Syring2019ConformancePropositions}. The axioms state what should hold when the measurement target is an overapproximation of the observed trace set by the model language.

\textbf{A1: Determinism.} A precision measure should be deterministic; that is, given the same event log and process model, it should always return the same value. This excludes measurements whose outcome depends on arbitrary implementation choices, such as choosing one of several possible replay paths or alignments.

\textbf{A2: Monotonicity under model-language inclusion.} If two fitting models both contain the observed trace set, and one model allows no more behavior than the other, then the more restrictive model should not receive lower precision:
\begin{equation}
  \traceset \subseteq \lang(M_1) \subseteq \lang(M_2)
  \Rightarrow
  \mathrm{prec}(L,M_1) \geq \mathrm{prec}(L,M_2).
\end{equation}

\textbf{A3: Flower model as maximal generality.} A flower model over $\Sigma$ allows every finite trace, $\lang(M_f)=\sigstar$. It is therefore the upper bound of behavioral generality: no model can allow more visible behavior over the same alphabet. A non-empty fitting log should obtain strictly higher precision on any proper model language than on the flower model:
\begin{equation}
  \emptyset \neq \traceset \subseteq \lang(M) \subset \sigstar
  \Rightarrow
  \mathrm{prec}(L,M) > \mathrm{prec}(L,M_f).
\end{equation}

\textbf{A4: Invariance under model-language equivalence.} Precision should depend on the behavior a model allows, not on the representation used to encode that behavior:
\begin{equation}
  \lang(M_1)=\lang(M_2)
  \Rightarrow
  \mathrm{prec}(L,M_1)=\mathrm{prec}(L,M_2).
\end{equation}

\textbf{A5: Monotonicity under adding fitting behavior.} If additional observed traces are added to the log and these traces fit the same model, precision should not decrease:
\begin{equation}
  \traceset_1 \subseteq \traceset_2 \subseteq \lang(M)
  \Rightarrow
  \mathrm{prec}(L_2,M) \geq \mathrm{prec}(L_1,M).
\end{equation}
The axiom expresses the evidential role of the log support: if a fixed model already allowed some behavior and that behavior is later observed, the model language has become better supported by the log, not less precise.

\section{Positioning with Related Work}

\paragraph{Replay-Based and Structural Precision.}

Classical precision measures operationalize overgeneralization through behavioral relations, replay states, or automata. State-of-the-art metrics such as ETConformance penalise continuations that a prefix's state enables in the model, but which are never observed after that prefix in the log ~\cite{MunozGama2010}. Alignment-based precision builds on optimal alignments ~\cite{Adriansyah2013AlignmentPrecision}. Projected and abstraction-based precision improve scalability by comparing projected or abstracted behavior ~\cite{Leemans2018Projected,Augusto2018AbstractCompare}. Negative-event and anti-alignment precision use artificial counterevidence or maximally distant model executions.

\paragraph{Monotone Quotients and Entropy-Based Measures.}

LMP is a direct instantiation of the monotone language-quotient framework of Polyvyanyy et al.~\cite{Polyvyanyy2020Monotone}. Their framework defines precision and recall using a language measure, forming quotients between a shared language and either the model or the log language. Existing instantiations include cardinality, which is suitable for finite languages, and entropy/eigenvalue-based measures, which capture the asymptotic magnitude of regular languages.
The contribution of LMP is a different language measure: probability mass under a fixed full-support trace prior. This keeps the quotient finite over $\sigstar$, preserves exact trace matching, and makes the score trace-mass decomposable. Unlike entropy-based quotients, LMP does not summarise language magnitude through global growth or information-theoretic value alone. 
\paragraph{Stochastic Conformance.}Stochastic conformance checking compares stochastic languages, that is, probability distributions over traces ~\cite{Leemans2019EMSC,Leemans2021StochasticPM}. 
In this sense, LMP is not a stochastic conformance measure. It does not consider whether the model allocates the same likelihoods to traces as the log. It also does not require a stochastic model. The prior $\mu$ is external and fixed; it is a measurement scale over traces. Therefore, LMP can be applied to ordinary non-stochastic models and remains invariant under model-language equivalence, even when two model structures would produce different trace probabilities under simulation.

\section{Language-Mass Precision}

\subsection{From Counting to Language Mass}

For finite languages, the direct precision quotient is
\begin{equation}
  \mathrm{Prec}_{\#}(L,M)=\frac{|\traceset \cap \lang(M)|}{|\lang(M)|}.
\end{equation}
This breaks down once $\lang(M)$ is infinite, as in case of loops, because with any
finite log the numerator collapses the quotient to $0$.
LMP replaces cardinality with a measure $\mu$ over traces. This lets infinite languages have finite and strictly monotone mass. A key point is that the same measure must be used for all the models being compared; otherwise, the basis of comparison changes.

\subsection{Trace Priors}\label{sec:quotients}

Let $\rho = (\rho_n)_{n \ge 0}$ be a \emph{length prior}, i.e.\ a probability
distribution on $\mathbb{N}$ with $\rho_n > 0$ for all $n$ and
$\sum_{n \ge 0} \rho_n = 1$, and let $\pi : \Sigma \to (0,1]$ be a full-support
\emph{activity prior} with $\sum_{a \in \Sigma} \pi(a) = 1$. The length prior
fixes how much mass each length class $\Sigma^n$ receives, while the activity
prior distributes that mass among traces of the same length; concrete length
priors are given in Section~\ref{sec:instantiations}. For a trace
$\sigma = \langle a_1, \dots, a_n \rangle$, we define the
\emph{reference trace measure} (or \emph{trace prior})
\begin{equation}\label{eq:mu-trace}
  \mu_{\rho,\pi}(\sigma) = \rho_n \prod_{i=1}^{n} \pi(a_i).
\end{equation}
For the empty trace, the empty product is one, so
$\mu_{\rho,\pi}(\varepsilon)=\rho_0$.  For a language $X\subseteq\Sigma^{*}$,
define
\begin{equation}\label{eq:mu-set}
  \mu_{\rho,\pi}(X)=\sum_{\sigma\in X}\mu_{\rho,\pi}(\sigma).
\end{equation}
Since $\Sigma^{*}$ is countable, we equip it with its power set as
$\sigma$-algebra; $\mu_{\rho,\pi}$ is therefore determined by its values on
singletons, and \eqref{eq:mu-set} is countable additivity.  All terms are
non-negative, so the sum converges absolutely and does not depend on the order
of summation.

Because $\rho$ sums to one and $\Sigma$ is finite, $\mu_{\rho,\pi}$ is a
probability measure over $\Sigma^{*}$.
Concretely, grouping traces by length and expanding the product,
\[
  \sum_{\sigma\in\Sigma^{*}}\mu_{\rho,\pi}(\sigma)
  =\sum_{n\geq0}\rho_n\!\!\sum_{\sigma\in\Sigma^{n}}\prod_{i=1}^{n}\pi(a_i)
  =\sum_{n\geq0}\rho_n\Bigl(\sum_{a\in\Sigma}\pi(a)\Bigr)^{\!n}
  =\sum_{n\geq0}\rho_n=1,
\]
so $\rho$ fixes how much mass each length class $\Sigma^{n}$ receives and
$\pi$ distributes that mass within it.  The same grouping applies to any
language:
\[
  \mu_{\rho,\pi}(X)=\sum_{n\geq0}\rho_n\,\pi^{n}\!\left(X\cap\Sigma^{n}\right),
  \qquad
  \pi^{n}(Y)=\sum_{\sigma\in Y}\;\prod_{i=1}^{n}\pi(a_i)\quad (Y\subseteq\Sigma^{n}),
\]
where each $\pi^{n}$ is itself a probability distribution on $\Sigma^{n}$.
We write $\mu$ for $\mu_{\rho,\pi}$ whenever $\rho$ and $\pi$ are clear from
the context.
Full support implies strict monotonicity: if $A \mathrel{\subsetneq} B\subseteq
\Sigma^{*}$, then $\mu(A)<\mu(B)$; indeed, $\mu(\emptyset)=0$, and
$\mu(B)-\mu(A)=\mu(B\setminus A)>0$ because $B\setminus A$ is non-empty and
every singleton carries positive mass.  
This makes $\mu$ a language measure in the sense of Polyvyanyy et
al.~\cite{Polyvyanyy2020Monotone}, whose definition requires exactly $m(\emptyset)=0$ and $m(A)<m(B)$
for $A\subsetneq B$, both established above,
so LMP is a precision quotient instantiated with the language measure $m=\mu$.
The novelty is therefore not the quotient machinery itself, but the use of a
normalized, full-support, trace-level additive measure over $\Sigma^{*}$.

To make this concrete, consider two models over $\Sigma = \{a, b\}$: a model
$M_1$ with language $\mathcal{L}(M_1) = \{a^k b : k \ge 0\}$ (a loop on $a$
followed by a single $b$), and the flower model $M_f$ of
Section~\ref{sec:axioms}, with $\mathcal{L}(M_f) = \Sigma^*$. Both languages
are countably infinite. Take $\pi(a) = \pi(b) = \tfrac{1}{2}$ and
$\rho_n = \left(\tfrac{1}{2}\right)^{n+1}$. Since $a^k b$ has length $k+1$,
\begin{equation}\label{eq:example-mass}
  \mu(\mathcal{L}(M_1))
  = \sum_{k=0}^{\infty} \mu(a^k b)
  = \sum_{k=0}^{\infty} \left(\tfrac{1}{2}\right)^{k+2}
                        \left(\tfrac{1}{2}\right)^{k+1}
  = \sum_{k=0}^{\infty} \left(\tfrac{1}{2}\right)^{2k+3}
  = \frac{1}{6},
\end{equation}
while $\mu(\mathcal{L}(M_f)) = \mu(\Sigma^*) = 1$. Where raw cardinality could
not distinguish the two countably infinite languages, $\mu$ assigns them
distinct, finite mass, recovering exactly the separation cardinality lacked.

\begin{definition}[Language-Mass Precision]
For an event log $L$, a model $M$, and a fixed full-support trace measure
$\mu$, chosen before, and held constant throughout, any comparison of
models or of logs, define
\begin{equation}\label{eq:LMP_MU}
  \mathrm{LMP}_{\mu}(L,M)=\frac{\mu(\traceset\cap\Lang(M))}{\mu(\Lang(M))}
\end{equation}
whenever $\mu(\Lang(M))>0$.  If the denominator is zero, define LMP to be zero
by convention.
\end{definition}

The
quotient always lies in $[0,1]$, since $\traceset\cap\Lang(M)\subseteq\Lang(M)$,
and equals $1$ exactly when $\Lang(M)\subseteq\traceset$, that is, when the
model permits nothing beyond what has been observed.

\medskip\noindent
\textit{Imprecision decomposition.}\;
Because $\mu$ is additive over individual traces, LMP also gives an exact
trace-level decomposition of imprecision.  Whenever $\mu(\Lang(M))>0$,
\begin{equation}\label{eq:imprecision-decomposition}
  1-\mathrm{LMP}_{\mu}(L,M)
  =\frac{\mu(\Lang(M)\setminus\traceset)}{\mu(\Lang(M))}
  =\sum_{\sigma\in\Lang(M)\setminus\traceset}\frac{\mu(\sigma)}{\mu(\Lang(M))}.
\end{equation}
The set $\Lang(M)\setminus\traceset$ may be infinite, but the sum converges:
its terms are non-negative and bounded above by $\mu(\Lang(M))$.  Writing
\[
  \iota(\sigma)=\frac{\mu(\sigma)}{\mu(\Lang(M))},
  \qquad \sigma\in\Lang(M)\setminus\traceset,
\]
for the \emph{imprecision share} of an unobserved admitted trace, these
shares are non-negative and sum exactly to $1-\mathrm{LMP}_{\mu}(L,M)$.
Thus, every unobserved but allowed trace has a concrete share of total
imprecision, relative to the declared trace prior.

Two properties of this decomposition should be stated plainly.  It is
exact and additive, unlike replay diagnostics, which distribute blame over
local states or alignment artefacts rather than over complete traces.  But
$\iota(\sigma)$ is determined by $\mu$ alone: under a uniform activity prior it
depends only on $|\sigma|$, so the induced ranking of unobserved traces is a
ranking by length.  The attribution is therefore a property of the declared
reference measure, not of the log or of the structure of $M$.

Grouping by length rather than by individual trace gives a second, coarser
decomposition.  For every $n$ with $\mu(\Lang(M)\cap\Sigma^{n})>0$ put
\[
  w_n=\frac{\mu(\Lang(M)\cap\Sigma^{n})}{\mu(\Lang(M))},
  \qquad
  p_n=\frac{\mu(\traceset\cap\Lang(M)\cap\Sigma^{n})}{\mu(\Lang(M)\cap\Sigma^{n})},
\]
so that $w_n\geq0$ with $\sum_n w_n=1$ and $p_n\in[0,1]$.  Additivity then
yields
\[
  \mathrm{LMP}_{\mu}(L,M)=\sum_{n\geq0} w_n\,p_n ,
\]
a convex combination of per-length coverages is weighted by the length prior 
$\rho$ and the log. Finiteness of $\traceset$ implies $p_n=0$ beyond the longest 
trace, bounding $\mathrm{LMP}_{\mu}(L,M)$ by the $\mu$-mass of $\Lang(M)$ up to 
that length.

\subsection{Geometric and Power-Law Instantiations}\label{sec:instantiations}

A geometric length prior is
\begin{equation}
  \rho^{\mathrm{geo}}_{n}=(1-\lambda)\lambda^{n},\qquad 0<\lambda<1 .
\end{equation}
With a uniform activity prior, $\pi(a)=1/|\Sigma|$, Equation~\eqref{eq:LMP_MU} becomes
\begin{equation}
  \mu^{\mathrm{geo}}_{\lambda}(\sigma)
  =(1-\lambda)\,\frac{\lambda^{|\sigma|}}{|\Sigma|^{|\sigma|}} .
\end{equation}
It provides a simple soft horizon: the total omitted length mass beyond $K$ is
$\lambda^{K+1}$; since every language receives at most the full length mass
of each class, $\mu(X\cap\Sigma^{>K})\leq\lambda^{K+1}$ for every
$X\subseteq\Sigma^{*}$, with equality only for $X\supseteq\Sigma^{n}$ at all
$n>K$.
The geometric family is not an arbitrary convenience: it is the only
memoryless length distribution on $\mathbb{N}$, and that is precisely the
property exploited in Section ~\ref{sec:exact-bounded-computation}, where it turns exact computation of
$\mu(\Lang(M))$ into a single linear solve over the states of a deterministic
automaton.  No other length prior admits such a one-shot solution.

A power-law length prior is
\begin{equation}
  \rho^{\mathrm{pow}}_{n}=\frac{(n+1)^{-\alpha}}{\zeta(\alpha)},\qquad \alpha>1 .
\end{equation}
With a uniform activity prior,
\begin{equation}
  \mu^{\mathrm{pow}}_{\alpha}(\sigma)
  =\frac{(|\sigma|+1)^{-\alpha}}{\zeta(\alpha)\,|\Sigma|^{|\sigma|}} .
\end{equation}
The normalising constant $\zeta(\alpha)$ is a global factor, so it cancels
in the LMP quotient, whether or not the languages involved are finite, but
it is required whenever an absolute mass is reported, for instance when
$\mu(\Lang(M))$ is compared against $\mu(\Sigma^{*})=1$.
The parameter $\alpha$ controls how strongly the prior concentrates on short
traces.  The geometric prior gives an exponential horizon; the power-law prior
gives a heavier-tailed alternative.
Bounding the power-law tail by the integral test,
\[
  \sum_{n>K}\rho^{\mathrm{pow}}_{n}
  \;\leq\;\frac{(K+1)^{1-\alpha}}{(\alpha-1)\,\zeta(\alpha)} ,
\]
which decays polynomially rather than geometrically.  Calibrated to the
same median length $\ell_{50}=10$ by the rule below, the two priors give
$\lambda=0.939$ and $\alpha=1.231$; beyond $K=100$ the geometric prior leaves
$1.7\times10^{-3}$ of the length mass, the power-law prior still
$3.0\times10^{-1}$.  Bounded enumeration (Section~\ref{sec:exact-bounded-computation}) is therefore a usable
approximation under a geometric prior and a poor one under a power-law prior,
and bounded power-law values should be read accordingly.

\medskip\noindent
\textit{Prior calibration.}\;
The prior is a declared measurement choice and should be fixed before comparing
models.  A practical default is to calibrate the length prior from the median
observed trace length $\ell_{50}$.  For the geometric prior, the cumulative
length mass is $F_{\lambda}(k)=1-\lambda^{k+1}$, so choosing
\begin{equation}
  \lambda_{50}=2^{-1/(\ell_{50}+1)}
\end{equation}
places half of the prior mass on traces of length at most $\ell_{50}$.  For the
power-law prior, $\alpha$ can be chosen analogously by solving
\begin{equation}
  \sum_{n=0}^{\ell_{50}}\frac{(n+1)^{-\alpha}}{\zeta(\alpha)}=\frac12 .
\end{equation}
This does not eliminate judgment, but it makes the choice explicit,
reproducible, and interpretable.

\noindent
Figure~\ref{fig:lmp} represents a worked instance of LMP.

\begin{figure*}[t]
  \centering
  \input{lmp-figure_new}
  \caption{A worked instance of Language-Mass Precision. The model~(a) has an
  infinite language; the log~(b) is composed by four variants. Under the
  reference measure~(c), slicing both languages by trace length~(d) decomposes
  the quotient as $\mathrm{LMP}=\sum_n w_n p_n$, shown in~(e).}
  \label{fig:lmp}

\end{figure*}

\subsection{Exact Computation and Bounded Approximation}
\label{sec:exact-bounded-computation}

LMP is defined over the full model language $\Lang(M)$, not over a sample of
generated traces.  Exact computation is therefore possible whenever the visible
language of the model is regular, i.e., accepted by some finite-state
automaton.  Model semantics typically yield this automaton in
nondeterministic form (an NFA, e.g., a reachability graph restricted to visible
transitions), which is then determinized into a DFA via the standard subset
construction.%

Let us assume a deterministic automaton $A=(Q,\Sigma,\delta,q_0,F)$ for $\Lang(M)$ and
an activity prior $\pi$.
If $\delta$ is partial, complete it with a non-accepting sink $q_{\perp}$
absorbing every undefined transition; $x_{q_{\perp}}=0$, so the sink may be
dropped from the system in practice.  Having $P$ for the resulting transition
matrix as,
\[
  P_{q,r}=\!\!\sum_{a:\,\delta(q,a)=r}\!\!\pi(a),
\]
which is row-stochastic because $\pi$ sums to one and $\delta$ is total.
Determinism means each accepted trace is counted once, so the $\pi$-mass of the
length-$n$ traces accepted from $q_0$ is $(P^{n}\mathbf{1}_F)_{q_0}$ and, for any
length prior $\rho$,
\[
  \mu(\Lang(M))=\sum_{n\geq0}\rho_n\,\bigl(P^{n}\mathbf{1}_F\bigr)_{q_0}.
\]

For the geometric prior, exact computation has a simple linear form.
Since $\sum_{n}(1-\lambda)\lambda^{n}P^{n}=(1-\lambda)(I-\lambda P)^{-1}$,
the series above collapses to a single solve:
\[
  x_q=(1-\lambda)\mathbf{1}_{q\in F}
      +\lambda\sum_{a\in\Sigma}\pi(a)\,x_{\delta(q,a)},
  \qquad\text{i.e.}\qquad
  (I-\lambda P)\,x=(1-\lambda)\mathbf{1}_F ,
\]

\begin{equation}\label{eq:geo-solve}
  x_q = (1-\lambda)\,\mathbf{1}_{q \in F}
        + \lambda \sum_{a \in \Sigma} \pi(a)\, x_{\delta(q,a)},
  \qquad\text{i.e.}\qquad
  (I - \lambda P)\, x = (1-\lambda)\,\mathbf{1}_F .
\end{equation}
The matrix $I - \lambda P$ is invertible: since $P$ is row-stochastic, its
induced $\infty$-norm (maximum absolute row sum) is $\|P\|_\infty = 1$, hence
$\|\lambda P\|_\infty = \lambda < 1$, the Neumann series
$\sum_{n \ge 0} (\lambda P)^n$ converges, and
$(I - \lambda P)^{-1} = \sum_{n \ge 0} (\lambda P)^n$. The system therefore has
a unique solution, and $\mu(\mathcal{L}(M)) = x_{q_0}$.

When such a finite-state representation is unavailable or too large, one can
approximate the LMP using bounded enumeration:
\[
  \mathrm{LMP}^{\leq K}_{\mu}(L,M)
  =\frac{\mu(\traceset\cap\Lang_{\leq K}(M))}{\mu(\Lang_{\leq K}(M))},
  \qquad \Lang_{\leq K}(M)=\Lang(M)\cap\Sigma^{\leq K}.
\]
For finite languages, this quantity is exact once $K$ exceeds the maximum
accepted trace length.  For infinite languages, however, it is only a
truncation.  If all log variants have a length of at most $K$, the numerator is
complete, but the denominator omits longer model traces, so bounded LMP
overestimates true precision by a computable amount: writing
$\varepsilon_K=\sum_{n>K}\rho_n$ for the omitted length mass,
\[
  0\;\leq\;\mathrm{LMP}^{\leq K}_{\mu}(L,M)-\mathrm{LMP}_{\mu}(L,M)
    \;\leq\;\mathrm{LMP}^{\leq K}_{\mu}(L,M)\,
            \frac{\varepsilon_K}{\mu(\Lang_{\leq K}(M))} .
\]
Every quantity on the right is available from the truncated computation,
with $\varepsilon_K=\lambda^{K+1}$ for the geometric prior and the bound of
Section~\ref{sec:instantiations} for the power-law prior.
Bounded values should therefore be reported as approximations, with this
bound attached, whereas exact LMP should be used whenever a finite-state
language representation is available.
\section{Axiomatic Properties}\label{sec:axioms}

\begin{theorem}
For any fixed full-support trace measure $\mu$ with positive denominator, LMP satisfies A1, A2, A4, and A5. It satisfies A3 for fitting non-empty logs and proper model-language subsets of $\sigstar$.
\end{theorem}

\begin{proof}
As observed above, $\mu$ is a language measure in the sense of Polyvyanyy et al.~\cite{Polyvyanyy2020Monotone}: it starts at zero and is strictly increasing because every trace has positive mass. LMP is therefore their precision quotient instantiated with $m=\mu$.

A2, A5, and A3 follow respectively from their fixed-numerator monotonicity result (Lemma~4.2), fixed-denominator monotonicity result (Lemma~4.3), and flower-model minimality corollary (Corollary~4.4). In each case, the relevant quantity is exactly the LMP numerator or denominator under $m=\mu$.

A1 holds because, once $L$, $M$, and $\mu$ are fixed, Equation~\eqref{eq:LMP_MU} is a deterministic function of the corresponding languages. A4 holds because the quotient is defined only in terms of $\traceset$ and $\lang(M)$; two models with the same model language have the same numerator and denominator.
\end{proof}

The theorem depends on fixing $\mu$ before comparison. If the prior is recomputed separately for each model or log, the measurement scale changes, meaning that the monotonicity proof can no longer be applied directly.

\section{Controlled Experiments}

The aim of the experiments is to test whether LMP behaves as a language-precision measure in controlled scenarios where the relevant relationships are known. 
These witness tests compare geometric LMP, power-law LMP, PM4Py precision metrics, and simple stochastic similarities. PM4Py metrics include token-based replay precision, alignment precision, and footprint precision~\cite{Berti2019PM4Py}. Stochastic similarities include Jensen-Shannon and Earth-Mover similarities, which are computed from visible-language or simulation-derived trace distributions. An implementation of LMP, together with the notebooks used to generate the experimental results reported in this paper, can be found in a public Python notebook repository on GitHub\footnote{\url{https://github.com/paoloceravolo/lmp-controlled-evaluation}}.

\subsection{Evaluating Real Event Logs }
To complement the controlled experiments, we evaluate LMP on three public event logs: Road Traffic Fine Management, Sepsis Cases, and BPI Challenge 2012 \cite{RoadFinesLog,SepsisLog,BPI2012Log}. For each log, we discover nine accepting Petri net models using five Inductive Miner hyperparameters ~\cite{Leemans2013Inductive}, three Heuristics Miner ~\cite{Weijters2011Heuristics}, and one $\alpha$-Miner algorithm ~\cite{Aalst2004Alpha}. Geometric and power-law LMP are computed with a uniform activity prior and a length prior calibrated from the observed variants. We also compute PM4Py token-based precision and fitness, and alignment-based precision and fitness when feasible. Sensitivity is assessed with respect to the length prior, the activity prior, and nested samples ranging from 10\% to 100\% of the cases. Rankings are compared within each log to avoid cross-log effects caused by differences in scale or alphabet.

Experiments used up to 36 CPU cores and 64~GB of memory. Discovery and metric jobs were limited to 3600 seconds, while BPI 2012 alignment runs used a 90-minute budget. LMP reachability and determinization were each capped at 200000 states and 300 seconds. Timeouts, state-limit violations, unsound nets, and unavailable external tools are reported explicitly rather than replaced by estimates. The real-log analysis therefore uses the nine discovered models per log, while finite-support sensitivity is evaluated on nested samples of 10, 25, 50, 75, and 100\% of cases, with ten replicates at each level.

\section{Results}\label{sec:result}

\textbf{Precision is distinct from fitness.} We compare three models: one with a language that is a strict subset of the log; one with a language that matches the log exactly; and one with a language that is a strict superset. Although the log does not fit the first model, LMP assigns it the same score as the model with an exact fit, since LMP is designed to measure only model-language overapproximation and cannot detect underfitting. PM4Py fitness metrics do detect it, so LMP must be read alongside fitness, not as a substitute for it.

\textbf{Language inclusion (A2).} In the clean A2 case, $\traceset=\lang(M_1)\subset\lang(M_2)$: $M_1$ matches the log support exactly (score $1$) and $M_2$ scores $\approx0.481$; alignment and footprint precision also decrease, while token-based replay stays at $1$. All metrics satisfy A2 here.

The decoy stress test isolates the axiom more sharply. $M_1$'s language is exactly the log support but its Petri net contains dead visible branches; $M_2$ is structurally cleaner but has a strictly larger language, so the A2 premise $\traceset\subseteq\lang(M_1)\subseteq\lang(M_2)$ still holds and A2 requires $\mathrm{prec}(L,M_1)\geq\mathrm{prec}(L,M_2)$. Table~\ref{tab:decoy} shows LMP satisfies this ($1.0000\geq0.8696$), while \emph{all three} PM4Py metrics \textbf{violate A2}, scoring the larger-language $M_2$ higher than the exact-language $M_1$ (token-based $0.3125<0.6667$; alignment $0.3125<0.7143$; footprint $0.3125<0.5000$). This confirms that replay-based precision is driven by local behaviour and net structure, rather than the model language itself.

\begin{table}[t]
\small
\centering
\caption{A2 decoy stress test. $M_1$ has exactly the log language but misleading dead visible branches; $M_2$ has a strictly larger model language. PM4Py metrics violate A2 by scoring $M_2>M_1$.}
\label{tab:decoy}
\begin{tabular}{lcc}
\toprule
Metric & $M_1$ decoy model & $M_2$ larger model \\
\midrule
LMP geometric & 1.0000 & 0.8696 \\
LMP power-law & 1.0000 & 0.8705 \\
PM4Py token-based precision & 0.3125 & 0.6667 \\
PM4Py alignment precision & 0.3125 & 0.7143 \\
PM4Py footprint precision & 0.3125 & 0.5000 \\
\bottomrule
\end{tabular}
\end{table}

\textbf{Flower model (A3).} The flower model $\lang(M_f)=\sigstar$ is the benchmark A3 uses to certify maximal generality: any proper fitting language must score strictly higher. Testing this correctly requires the \emph{exact} language mass, not a truncated one. Bounded playout at $K=3$ overestimates the geometric flower score, since its denominator omits tail mass beyond depth $K$: exact $0.001608$ vs.\ bounded $\approx0.0021$ (Table~\ref{tab:flower}). This overestimation would narrow and, in principle, eliminate the margin that A3 requires over the score of a proper model, so exact computation is necessary to verify A3 rather than merely approximate it.

\begin{table}[t]
\small
\centering
\caption{Flower-model precision. Bounded LMP overestimates the exact score, narrowing the margin A3 requires.}
\label{tab:flower}
\begin{tabular}{lc}
\toprule
Metric & Flower score \\
\midrule
LMP geometric, bounded $K=3$ & 0.0021 \\
LMP geometric, exact & 0.001608 \\
LMP power-law, bounded $K=3$ & about 0.0007 \\
LMP power-law, exact & about 0.000594 \\
PM4Py token-based precision & 0.2500 \\
PM4Py alignment precision & 0.2500 \\
PM4Py footprint precision & 0.1250 \\
\bottomrule
\end{tabular}
\end{table}

\textbf{Model-language equivalence (A4).} Two sub-experiments probe A4. First, direct-choice and silent-routing models share a visible language: LMP assigns both the required identical value, as do alignment and footprint precision, but PM4Py \textbf{token-based replay precision violates A4}, since it is sensitive to the routing structure despite $\lang(M_1)=\lang(M_2)$.

Second, we compare two models with the same four-trace visible language but different internal branching. Both score $1$ under LMP, and language-derived stochastic similarities (JS, EMD on the uniform language distribution) are also equal by construction (Table~\ref{tab:stochastic-a4}) — these correctly satisfy A4, since they are derived from the visible language alone. Random simulation over enabled transitions, however, yields different trace distributions (direct model $\approx0.25$ each; silent-routing model $\approx0.163,0.169,0.334,0.334$), so \emph{simulation}-derived stochastic similarity differs (JS $1.0000$ vs.\ $0.9790$; EMD $\approx0.998$--$0.999$ vs.\ $\approx0.9687$). This is \textbf{not} an A4 violation: simulation-based stochastic conformance measures a different quantity than language precision, and A4 does not constrain it.

\begin{table}[t]
\small
\centering
\caption{Same visible model language, different simulation-induced stochastic language. Language-based metrics correctly satisfy A4; simulation-based metrics differ because they measure a different quantity (stochastic, not language, conformance).}
\label{tab:stochastic-a4}
\begin{tabular}{lcc}
\toprule
Metric & Direct model & Silent-routing model \\
\midrule
LMP geometric & 1.0000 & 1.0000 \\
LMP power-law & 1.0000 & 1.0000 \\
JS, uniform language distribution & 1.0000 & 1.0000 \\
EMD, uniform language distribution & 1.0000 & 1.0000 \\
Simulation JS similarity & approx. 1.0000 & approx. 0.9790 \\
Simulation EMD similarity & approx. 0.998--0.999 & approx. 0.9687 \\
\bottomrule
\end{tabular}
\end{table}

\textbf{Adding fitting behavior (A5).} We fix a model and evaluate three increasingly complete fitting logs, $\traceset_1\subseteq\traceset_2\subseteq\traceset_3\subseteq\lang(M)$. LMP increases monotonically, $0.3333\to0.6667\to1.0000$. In this experiment, the PM4Py token-based and alignment precision also increase, and the footprint precision matches the LMP values exactly. All metrics satisfy A5, indicating that A5 is not the point at which replay-based metrics typically fail.

\textbf{Computation.}\label{sec:computation-results}
Given the language representation, LMP is efficient: median quotient computation was $\approx10^{-5}$s; the dominant cost lies upstream, in obtaining that representation.

\noindent
\textbf{Evaluation on Real Event Logs.}
Token-based precision and fitness are available for all 27 models, while alignment-based metrics are available for 19/27. Exact geometric LMP completes for 17/27 models (6/9 Road Fines, 6/9 Sepsis, 5/9 BPI 2012). The ten failures are Heuristics Miner or $\alpha$-Miner models that exceed the reachability/DFA-state budget because of state-space explosion, whereas all Inductive Miner models complete. One $\alpha$-Miner model is also unsound and rejected by the alignment procedure. Token precision and geometric LMP are reported as minimum--median--maximum. Kendall's $\tau_b$ denotes the minimum rank correlation across tested prior settings, with $\tau_b=1$ indicating unchanged rankings. Table~\ref{tab:real-log-summary} summarises the results; power-law scores are omitted due to wide bounds.

\begin{table*}[ht!]
\small
\centering
\caption{Real-event-log summary. $\tau_b$ denotes the minimum rank correlation across prior-sensitivity settings.}
\label{tab:real-log-summary}

\begin{tabular}{@{}lccc@{}}
\toprule
Dataset &
Cases / Variants / Activities &
\shortstack{Exact LMP$_{\mathrm{geo}}$\\(of 9)} &
\shortstack{Min. $\tau_b$\\(length / activity prior)} \\
\midrule
Road Fines & 150{,}370 / 231 / 11 & 6 & 0.867 / 0.600 \\
Sepsis & 1{,}050 / 846 / 16 & 6 & 1.000 / 1.000 \\
BPI 2012 & 13{,}087 / 4{,}366 / 24 & 5 & 1.000 / 1.000 \\
\bottomrule
\end{tabular}

\medskip
\begin{tabular}{@{}lcc@{}}
\toprule
Dataset &
\shortstack{Token precision\\(min--med--max)} &
\shortstack{LMP$_{\mathrm{geo}}$\\(min--med--max)} \\
\midrule
Road Fines & 0.582--0.753--0.993 & 0.057--0.105--0.990 \\
Sepsis & 0.258--0.493--0.719 & $<0.001$--$<0.001$--0.004 \\
BPI 2012 & 0.105--0.154--0.395 & $<0.001$--0.014--0.382 \\
\bottomrule
\end{tabular}
\end{table*}

Road Fines shows the clearest divergence between LMP and token-based precision and the highest sensitivity to the activity prior ($\tau_b=0.600$). Length-prior sensitivity is limited: only the most extreme power-law setting changes the Road Fines ranking ($\tau_b=0.867$), while all other settings preserve it. Sepsis and BPI 2012 remain stable under both length- and activity-prior variations ($\tau_b=1.000$). Score magnitudes should be interpreted within each log rather than across datasets, since LMP depends on the activity alphabet, observed support, model language, and reference measure.

\section{Discussion}

\paragraph{Positioning Relative to Existing Measures.}
Section \ref{sec:quotients} positions LMP formally as an instantiation of~\cite{Polyvyanyy2020Monotone}, with a full support trace probability measure replacing their cardinality and entropy instantiations. Controlled experiments confirm the differences between LMP and PM4Py's replay based metrics, which depend on replay choices or Petri net structure (Table~\ref{tab:decoy}); stochastic conformance targets frequencies and likelihoods that LMP is deliberately blind to (Table~\ref{tab:stochastic-a4}); and partial matching spectra credit near matches. LMP targets exact model language precision and complements, rather than replacing, the other metrics.
\paragraph{Real Event Logs and Traditional Metrics}
The real event log results show that LMP and replay-based precision can rank models differently, most notably for Road Fines, due to differences in prior-weighted supported language mass.  Sensitivity to the trace-length prior is low overall. Within each dataset and prior family, model rankings remain unchanged across the reported settings except for the most extreme Road Fines power-law case, where Kendall's $\tau_b=0.867$. Activity-prior sensitivity is dataset dependent: rankings remain unchanged for Sepsis and BPI 2012, whereas Road Fines exhibits a more pronounced shift, with $\tau_b=0.600$. This is consistent with the analysis in Section \ref{sec:result}, since for model languages that are not ordered by inclusion, changes in the prior can alter their relative mass and therefore their ranking. Reducing the observed support to nested samples from 10\% to 100\% of cases likewise preserves the model rankings, although the score magnitudes vary. Reducing observed support may change score magnitudes without altering model rankings. Fitness measures replayability, replay-based precision captures excessive behaviour under replay semantics, and LMP measures language-level overgeneralisation under a fixed reference measure.

\paragraph{Trace-Level Attribution of Imprecision}
\label{sec:trace-attribution}

Imprecision decomposition described in Equation~\eqref{eq:imprecision-decomposition} makes trace-level attribution precise: each unseen variant $\sigma\in\lang(M)\setminus\traceset$ contributes $\mu(\sigma)/\mu(\lang(M))$ to total imprecision. 

\paragraph{Choice of Prior}

The prior is part of the metric, not an implementation detail.  However, non-inclusion comparisons can be prior-sensitive and should be reported as such, this is similar to declaring a distance function in earth-mover similarity or a tolerance level in partial matching.

\paragraph{Limitations}
\label{sec:limitations}

LMP is support-based, meaning repeated observations of the same trace do not change the score. This is appropriate for the Tax-style axioms, but not for evaluating stochastic fidelity. Finite logs cannot prove that unobserved behaviour is impossible. LMP's precision is relative to the observed support and the chosen prior. Exact computation can be difficult for rich or highly concurrent models (Section \ref{sec:exact-bounded-computation}); bounded playout is useful but must be reported as an approximation.

\section{Conclusion}

We introduced Language-Mass Precision, a quotient-based language precision measure for process mining. LMP instantiates the monotone language-quotient framework of \cite{Polyvyanyy2020Monotone} with a fixed, full-support probability mass over traces, a reference measure, not an empirical stochastic model, that makes language precision well-defined for infinite languages and, being additive over traces, decomposes imprecision into individual trace-level contributions, unlike cardinality or eigenvalue-based instantiations of the same framework.

The contribution is therefore both conceptual and methodological. LMP isolates exact model-language precision under an explicit, data-calibrated trace-mass scale. Future work should scale exact computation to highly concurrent models and develop diagnostic tools for trace level attribution using LMP's additive decomposition.

\section*{Acknowledgments}
The authors used a large language model (LLM) to enhance the readability and clarity of the text. The authors reviewed and edited all suggestions and take full responsibility for the manuscript.

This work was supported by the Italian Ministry of University and Research (MUR) under the PRIN 2022 program--\emph{Scorrimento delle graduatorie} (D.D. n. 104 of February 2, 2022, and subsequent scrolling measures), project aRtificial intElligence for Process Analytics (REPA), CUP J53C24002640006 and G53C24000760006.

\bibliographystyle{plainnat}
\bibliography{lmp_icpm_references}

\end{document}

%% file: lmp-figure_new.tex
\newcommand{\panel}[1]{\textbf{#1}}

\begin{minipage}{\linewidth}
\footnotesize
\setlength{\tabcolsep}{4pt}

\begin{minipage}[t][43mm][t]{0.390\linewidth}\vspace{0pt}
\centering
\begin{tikzpicture}[x=9.2mm, y=7.0mm]
  \node[place] (i)  at (0,0)    {};  \node[tok] at (0,0) {};
  \node[tran]  (ta) at (1,0)    {$a$};
  \node[place] (p1) at (2,0)    {};
  \node[tran]  (tb) at (3,0.85) {$b$};
  \node[tran]  (tc) at (3,-0.85){$c$};
  \node[place] (p2) at (4,0)    {};
  \node[tran]  (td) at (5,0)    {$d$};
  \node[place] (o)  at (6,0)    {};
  \node[sil]   (tt) at (3,-1.95){};
  \node[font=\scriptsize] at (3,-2.62) {$\tau$};
  \draw[arc] (i)--(ta);   \draw[arc] (ta)--(p1);
  \draw[arc] (p1)--(tb);  \draw[arc] (p1)--(tc);
  \draw[arc] (tb)--(p2);  \draw[arc] (tc)--(p2);
  \draw[arc] (p2)--(td);  \draw[arc] (td)--(o);
  \draw[arc] (p2) -- (4,-1.95) -- (tt);
  \draw[arc] (tt) -- (2,-1.95) -- (p1);
\end{tikzpicture}

\smallskip
$\Lang(M)=\{\,a\,w\,d \;:\; w\in\{b,c\}^{+}\,\}$\\[2pt]
$|\Lang(M)\cap\Sigma^{n}|=2^{\,n-2}$ \quad\textup{---}\quad infinite, with a loop tail

\vfill
\panel{(a) an infinite model language}
\end{minipage}%
\hfill
\begin{minipage}[t][43mm][t]{0.225\linewidth}\vspace{0pt}
\centering
\begin{tabular}{@{}lr@{}}
\toprule
variant & cases \\
\midrule
$\langle a,b,d\rangle$   & 412 \\
$\langle a,c,d\rangle$   & 88 \\
$\langle a,b,b,d\rangle$ & 7 \\
$\langle a,b,c,d\rangle$ & 3 \\
\midrule
$|\logsup|$ & 4 \\
\bottomrule
\end{tabular}

\vfill
\panel{(b) the log variants}
\end{minipage}%
\hfill
\begin{minipage}[t][43mm][t]{0.345\linewidth}\vspace{0pt}
\centering
$\rho_n=(1-\lambda)\lambda^{n},\qquad \lambda=\tfrac12$\\[3.5pt]
$\pi(a)=\pi(b)=\pi(c)=\pi(d)=\tfrac14$\\[4.5pt]
$\mu(\sigma)=\rho_{|\sigma|}\,4^{-|\sigma|}
 \;\Longrightarrow\; \mu(\Sigma^{*})=1$\\[4.5pt]
{\scriptsize a reference ruler on $\Sigma^{*}$, fixed before any comparison}

\vfill
\panel{(c) the trace measure}
\end{minipage}

\vspace{3mm}
{\color{rule}\hrule height .4pt}
\vspace{3mm}

\begin{minipage}[t]{0.445\linewidth}\vspace{0pt}
\centering
\begin{minipage}[t][29mm][t]{\linewidth}\vspace{0pt}
\centering
{\scriptsize
\setlength{\tabcolsep}{2.0pt}
\renewcommand{\arraystretch}{1.08}
\begin{tabular}{@{}crrcccc@{}}
\toprule
$n$ & $|M_n|$ & $|L_n|$ & $\mu(M_n)$ & $w_n$ & $p_n$ & $w_np_n$ \\
\midrule
$3$      & $2$      & $2$ & $1/512$   & $3/4$   & $1$   & $3/4$  \\
$4$      & $4$      & $2$ & $1/2048$  & $3/16$  & $1/2$ & $3/32$ \\
$5$      & $8$      & $0$ & $1/8192$  & $3/64$  & $0$   & $0$    \\
$6$      & $16$     & $0$ & $1/32768$ & $3/256$ & $0$   & $0$    \\
$\geq 7$ & $\infty$ & $0$ & $1/98304$ & $1/256$ & $0$   & $0$    \\
\midrule
         &          &     & $1/384$   & $1$     &       & $27/32$ \\
\bottomrule
\end{tabular}
}
\vfill
\end{minipage}

\smallskip
\begin{minipage}{0.98\linewidth}\centering
\panel{(d) both languages sliced by trace length}\\[1pt]
{\scriptsize
$M_n=\Lang(M)\cap\Sigma^n$,\quad
$L_n=\logsup\cap\Sigma^n$\\[-1pt]
$w_n=\mu(M_n)/\mu(\Lang(M))$,\quad
$p_n=\mu(L_n)/\mu(M_n)$}
\end{minipage}
\end{minipage}%
\hfill
\begin{minipage}[t]{0.525\linewidth}\vspace{0pt}
\centering
\begin{minipage}[t][29mm][t]{\linewidth}\vspace{0pt}
\centering
\begin{tikzpicture}[x=6.8cm, y=1cm]
  \def\bh{0.115}
  \foreach \t in {0,0.25,0.5,0.75,1}{
    \draw[rule, line width=.4pt] (\t,0.12) -- (\t,-1.62);
    \node[font=\scriptsize, anchor=south, inner sep=1.5pt] at (\t,0.12) {$\t$};}
  \foreach \n/\y/\w/\wp in {3/0/0.75/0.75, 4/-0.3/0.1875/0.09375,
                            5/-0.6/0.046875/0, 6/-0.9/0.01171875/0,
                            7/-1.2/0.00390625/0}{
    \fill[accl] (0,\y-\bh) rectangle (\w,\y+\bh);
    \ifdim\wp pt>0pt \fill[acc] (0,\y-\bh) rectangle (\wp,\y+\bh);\fi
    \draw[line width=.4pt] (0,\y-\bh) rectangle (\w,\y+\bh);
    \node[font=\scriptsize, anchor=east, inner sep=3pt] at (0,\y)
      {\ifnum\n=7 $n\!\geq\!7$\else $n\!=\!\n$\fi};}
  \draw[rule, line width=.4pt] (0,-1.44) -- (1,-1.44);
  \fill[accl] (0,-1.62-\bh) rectangle (1,-1.62+\bh);
  \fill[acc]  (0,-1.62-\bh) rectangle (0.84375,-1.62+\bh);
  \draw[line width=.55pt] (0,-1.62-\bh) rectangle (1,-1.62+\bh);
  \node[font=\scriptsize, anchor=east, inner sep=3pt] at (0,-1.62) {total};
  \draw[dashed, line width=.45pt] (0.9375,-1.74) -- (0.9375,0.02);
  \draw[line width=.5pt] (0.84375,-1.745) -- (0.84375,-1.80);
  \node[font=\scriptsize, anchor=north east, inner sep=1.5pt] at (0.855,-1.79)
    {$27/32$};
  \draw[line width=.5pt] (0.9375,-1.745) -- (0.9375,-1.80);
  \node[font=\scriptsize, anchor=north west, inner sep=1.5pt] at (0.928,-1.79)
    {$15/16$};
\end{tikzpicture}
\vfill
\end{minipage}

\smallskip
\begin{minipage}{0.96\linewidth}\centering
\panel{(e) the quotient, layer by layer}\\[1pt]
{\scriptsize bar length $=w_n$; \textcolor{acc}{filled part} $=w_np_n$.\\[-1pt]
The dashed bound is the maximum attainable with traces of length $\leq4$.}
\end{minipage}

\vspace{2mm}
$\displaystyle
\mathrm{LMP}_{\mu}(L,M)=
\frac{\mu(\logsup\cap\Lang(M))}{\mu(\Lang(M))}
=\frac{9/4096}{1/384}
=\textcolor{acc}{\frac{27}{32}}$

\vspace{1.5mm}
\begin{minipage}{0.96\linewidth}\centering
{\scriptsize For the flower model, $\mu(\Sigma^{*})=1$ and
$\mathrm{LMP}=9/4096$, i.e., smaller by a factor of $384$.}
\end{minipage}
\end{minipage}

\end{minipage}

%% file: lmp_icpm_references.bib
@book{vanDerAalst2016,
  author    = {van der Aalst, Wil M. P.},
  title     = {Process Mining: Data Science in Action},
  edition   = {2},
  publisher = {Springer},
  year      = {2016}
}

@article{ceravolo2024tuning,
  title={Tuning machine learning to address process mining requirements},
  author={Ceravolo, Paolo and Junior, Sylvio Barbon and Damiani, Ernesto and Van der Aalst, Wil},
  journal={IEEE access},
  volume={12},
  pages={24583--24595},
  year={2024},
  publisher={IEEE}
}

@inproceedings{tavares2022automating,
  title={Automating process discovery through meta-learning},
  author={Tavares, Gabriel Marques and Junior, Sylvio Barbon and Damiani, Ernesto},
  booktitle={International Conference on Cooperative Information Systems},
  pages={205--222},
  year={2022},
  organization={Springer}
}

@book{Carmona2018,
  author    = {Carmona, Josep and van Dongen, Boudewijn F. and Solti, Andreas and Weidlich, Matthias},
  title     = {Conformance Checking: Relating Processes and Models},
  publisher = {Springer},
  year      = {2018}
}

@inproceedings{Buijs2012,
  author    = {Buijs, Joos C. A. M. and van Dongen, Boudewijn F. and van der Aalst, Wil M. P.},
  title     = {On the Role of Fitness, Precision, Generalization and Simplicity in Process Discovery},
  booktitle = {On the Move to Meaningful Internet Systems: {OTM} 2012},
  series    = {Lecture Notes in Computer Science},
  volume    = {7565},
  pages     = {305--322},
  publisher = {Springer},
  year      = {2012}
}

@article{Tax2018,
  author  = {Tax, Niek and Lu, Xixi and Sidorova, Natalia and Fahland, Dirk and van der Aalst, Wil M. P.},
  title   = {The Imprecisions of Precision Measures in Process Mining},
  journal = {Information Processing Letters},
  volume  = {135},
  pages   = {1--8},
  year    = {2018},
  doi     = {10.1016/j.ipl.2018.01.013}
}

@inproceedings{MunozGama2010,
  author    = {Mu{\~n}oz-Gama, Jorge and Carmona, Josep},
  title     = {A Fresh Look at Precision in Process Conformance},
  booktitle = {Business Process Management},
  series    = {Lecture Notes in Computer Science},
  volume    = {6336},
  pages     = {211--226},
  publisher = {Springer},
  year      = {2010},
  doi       = {10.1007/978-3-642-15618-2_16}
}

@inproceedings{Adriansyah2013AlignmentPrecision,
  author    = {Adriansyah, Arya and Mu{\~n}oz-Gama, Jorge and Carmona, Josep and van Dongen, Boudewijn F. and van der Aalst, Wil M. P.},
  title     = {Alignment Based Precision Checking},
  booktitle = {Business Process Management Workshops},
  series    = {Lecture Notes in Business Information Processing},
  volume    = {132},
  pages     = {137--149},
  publisher = {Springer},
  year      = {2013},
  doi       = {10.1007/978-3-642-36285-9_15}
}

@article{Leemans2018Projected,
  author  = {Leemans, Sander J. J. and Fahland, Dirk and van der Aalst, Wil M. P.},
  title   = {Scalable Process Discovery and Conformance Checking},
  journal = {Software and Systems Modeling},
  volume  = {17},
  number  = {2},
  pages   = {599--631},
  year    = {2018}
}

@inproceedings{Augusto2018AbstractCompare,
  author    = {Augusto, Adriano and Armas-Cervantes, Abel and Conforti, Raffaele and Dumas, Marlon and La Rosa, Marcello and Reissner, Daniel},
  title     = {Abstract-and-Compare: A Family of Scalable Precision Measures for Automated Process Discovery},
  booktitle = {Business Process Management},
  series    = {Lecture Notes in Computer Science},
  volume    = {11080},
  pages     = {158--175},
  publisher = {Springer},
  year      = {2018}
}

@incollection{Syring2019ConformancePropositions,
  author    = {Syring, Anja F. and Tax, Niek and van der Aalst, Wil M. P.},
  title     = {Evaluating Conformance Measures in Process Mining Using Conformance Propositions},
  booktitle = {Transactions on Petri Nets and Other Models of Concurrency {XIV}},
  series    = {Lecture Notes in Computer Science},
  volume    = {11790},
  pages     = {192--221},
  publisher = {Springer},
  year      = {2019}
}

@article{Janssenswillen2017QualityMeasures,
  author  = {Janssenswillen, Gert and Donders, Niels and Jouck, Toon and Depaire, Beno{\^i}t},
  title   = {A Comparative Study of Existing Quality Measures for Process Discovery},
  journal = {Information Systems},
  volume  = {71},
  pages   = {1--15},
  year    = {2017}
}

@article{Polyvyanyy2020Monotone,
  author  = {Polyvyanyy, Artem and Solti, Andreas and Weidlich, Matthias and Di Ciccio, Claudio and Mendling, Jan},
  title   = {Monotone Precision and Recall Measures for Comparing Executions and Specifications of Dynamic Systems},
  journal = {ACM Transactions on Software Engineering and Methodology},
  volume  = {29},
  number  = {3},
  articleno = {17},
  pages   = {1--41},
  year    = {2020},
  doi     = {10.1145/3387909}
}

@inproceedings{Kalenkova2019,
  author    = {Kalenkova, Anna A. and Polyvyanyy, Artem},
  title     = {Monotone Conformance Checking for Partially Matching Designed and Observed Processes},
  booktitle = {International Conference on Process Mining ({ICPM})},
  pages     = {81--88},
  publisher = {{IEEE}},
  year      = {2019}
}

@inproceedings{Leemans2019EMSC,
  author    = {Leemans, Sander J. J. and Syring, Anja F. and van der Aalst, Wil M. P.},
  title     = {Earth Movers' Stochastic Conformance Checking},
  booktitle = {Business Process Management Forum},
  series    = {Lecture Notes in Business Information Processing},
  volume    = {360},
  pages     = {127--143},
  publisher = {Springer},
  year      = {2019},
  doi       = {10.1007/978-3-030-26643-1_8}
}

@article{Leemans2021StochasticPM,
  author  = {Leemans, Sander J. J. and van der Aalst, Wil M. P. and Brockhoff, Tobias and Polyvyanyy, Artem},
  title   = {Stochastic Process Mining: Earth Movers' Stochastic Conformance},
  journal = {Information Systems},
  volume  = {102},
  pages   = {101724},
  year    = {2021},
  doi     = {10.1016/j.is.2021.101724}
}

@article{Leemans2023StochasticAware,
  author  = {Leemans, Sander J. J. and Polyvyanyy, Artem},
  title   = {Stochastic-Aware Precision and Recall Measures for Conformance Checking in Process Mining},
  journal = {Information Systems},
  volume  = {115},
  pages   = {102197},
  year    = {2023},
  doi     = {10.1016/j.is.2023.102197}
}

@inproceedings{Polyvyanyy2020Entropic,
  author    = {Polyvyanyy, Artem and Moffat, Alistair and Garc{\'{i}}a-Ba{\~n}uelos, Luciano},
  title     = {An Entropic Relevance Measure for Stochastic Conformance Checking in Process Mining},
  booktitle = {2nd International Conference on Process Mining ({ICPM})},
  pages     = {97--104},
  publisher = {{IEEE}},
  year      = {2020}
}

@inproceedings{Berti2019PM4Py,
  author    = {Berti, Alessandro and van Zelst, Sebastiaan J. and van der Aalst, Wil M. P.},
  title     = {Process Mining for Python ({PM4Py}): Bridging the Gap Between Process- and Data Science},
  booktitle = {Proceedings of the {ICPM} Demo Track 2019},
  series    = {{CEUR} Workshop Proceedings},
  volume    = {2374},
  pages     = {13--16},
  year      = {2019}
}

@misc{RoadFinesLog,
  author       = {{Eindhoven University of Technology}},
  title        = {Road Traffic Fine Management Process},
  publisher    = {4TU.ResearchData},
  year         = {2015},
  doi          = {10.4121/uuid:270fd440-1057-4fb9-89a9-b699b47990f5}
}

@misc{SepsisLog,
  author       = {Mannhardt, Felix},
  title        = {Sepsis Cases -- Event Log},
  publisher    = {4TU.ResearchData},
  year         = {2016},
  doi          = {10.4121/uuid:915d2bfb-7e84-49ad-a286-dc35f063a460}
}

@misc{BPI2012Log,
  author       = {{BPI Challenge}},
  title        = {BPI Challenge 2012 Event Log},
  publisher    = {4TU.ResearchData},
  year         = {2012},
  doi          = {10.4121/uuid:3926db30-f712-4394-aebc-75976070e91f}
}

@inproceedings{Leemans2013Inductive,
  author       = {Leemans, Sander J. J. and Fahland, Dirk and van der Aalst, Wil M. P.},
  title        = {Discovering Block-Structured Process Models from Event Logs -- A Constructive Approach},
  booktitle    = {Applications and Theory of Petri Nets and Concurrency},
  series       = {Lecture Notes in Computer Science},
  volume       = {7927},
  pages        = {311--329},
  publisher    = {Springer},
  year         = {2013},
  doi          = {10.1007/978-3-642-38697-8_17}
}

@inproceedings{Weijters2011Heuristics,
  author       = {Weijters, A. J. M. M. and Ribeiro, J. T. S.},
  title        = {Flexible Heuristics Miner (FHM)},
  booktitle    = {Proceedings of the IEEE Symposium on Computational Intelligence and Data Mining},
  pages        = {310--317},
  publisher    = {IEEE},
  year         = {2011},
  doi          = {10.1109/CIDM.2011.5949453}
}

@article{Aalst2004Alpha,
  author       = {van der Aalst, Wil M. P. and Weijters, A. J. M. M. and Maruster, L.},
  title        = {Workflow Mining: Discovering Process Models from Event Logs},
  journal      = {IEEE Transactions on Knowledge and Data Engineering},
  volume       = {16},
  number       = {9},
  pages        = {1128--1142},
  year         = {2004},
  doi          = {10.1109/TKDE.2004.47}
}
